\documentclass[a4paper]{fairmeta}

\usepackage{amsmath,amssymb}
\usepackage{colortbl}

\setcitestyle{square,numbers,sort&compress,citesep={,}}
\graphicspath{{figures/}}
\hypersetup{
  pdftitle={GoodRUA: A Practical Recipe for Efficient Post-Training of Robot-Use Agents},
  pdfauthor={}
}

\newcommand{\hy}{\text{-}}

\newcounter{algcounter}
\renewcommand{\thealgcounter}{\arabic{algcounter}}

\title{GoodRUA: A Practical Recipe for Efficient Post-Training of Robot-Use Agents}

\author[1,2]{Jianlei Chang}
\author[2,3,\dagger]{Weiyu Guo}
\author[1,*]{Xiangyu Xu}
\affiliation[1]{Xi'an Jiaotong University}
\affiliation[2]{AI\textsuperscript{2} Robotics}
\affiliation[3]{The Chinese University of Hong Kong}
\contribution[\dagger]{Project leader}
\contribution[*]{Corresponding author}

\abstract{%
  {\sffamily\bfseries\color{metablue} Abstract}\quad
  Robot-use agents (RUAs) leverage the reasoning and coding capabilities of vision-language models to perform robotic manipulation through closed-loop interactions. While online reinforcement learning (RL) has shown promise in improving RUAs, low learning efficiency and limited generalization remain key challenges. Under binary terminal rewards, group relative policy optimization (GRPO) suffers from two sources of inefficiency: all-success rollout groups waste computational resources on already-mastered layouts, while all-failure groups provide no learning signal, causing exploration to stall on challenging tasks. In this work, we systematically explore practical strategies to address these challenges and establish \textbf{GoodRUA}, a strong and efficient baseline for RUA post-training. Specifically, we dynamically allocate rollout budgets toward layouts that are likely to yield informative learning signals. To address the exploration cold-start problem on challenging tasks, we employ corrective on-policy distillation, in which a teacher provides corrections at intermediate states of unsuccessful student-generated trajectories to bootstrap autonomous exploration. We further incorporate group-consistent visual augmentation to improve generalization. Compared with Fast-RUA under the same model initialization and number of RL updates, GoodRUA increases the proportion of informative rollout groups from 17.9\% to 51.0\%, achieving a 3.37$\times$ speedup in rollout collection and a 2.42$\times$ speedup in overall online training. Meanwhile, GoodRUA achieves success rates of 98.50\%, 88.12\%, and 86.79\% on LIBERO, LIBERO-PRO, and LIBERO-Plus, outperforming Fast-RUA by 6.50, 3.75, and 2.86 percentage points, respectively, while reaching 92\% on LIBERO 5.0$\times$ faster. We hope that GoodRUA and our empirical findings will provide a strong foundation for future research on robot-use agents.%
}

\metadata[Keywords]{Embodied Manipulation,\; Online Reinforcement Learning,\; GRPO,\; Dynamic Quota Sampling,\; Corrective On-Policy Distillation}

\begin{document}

\maketitle

\section{Introduction}
\label{sec:intro}

Robot-use agents (RUAs) leverage vision-language models (VLMs) to control robots by generating and executing code through multi-turn interactions with the environment~\cite{openrua}. Recent advances in RUAs introduce dedicated tools for low-level perception, geometric computation, and motion control, allowing VLMs to focus on high-level reasoning and manipulation planning while reducing computational overhead~\cite{fastrua}. Beyond supervised fine-tuning (SFT), online reinforcement learning (RL), particularly Group Relative Policy Optimization (GRPO)~\cite{grpo}, has shown great promise in improving RUA capabilities through autonomous trial and error using only binary task-completion rewards. Despite this progress, the efficiency and generalization of online post-training remain significant challenges.

A major challenge in RUA post-training is the low learning efficiency of online RL. Under binary terminal rewards, GRPO derives informative relative advantages only from mixed rollout groups containing both successful and failed trajectories. In contrast, all-win and all-fail groups provide no learning signal through group-relative advantage estimation (Figure~\ref{fig:framework}a). As training progresses, an increasing number of mastered layouts repeatedly produce all-win groups, consuming substantial computational resources without contributing to policy improvement. Meanwhile, challenging layouts, particularly those involving long-horizon manipulation, may consistently produce all-fail groups, resulting in a cold-start problem where the agent struggles to discover its first successful trajectory. Although existing approaches alleviate these issues through rollout filtering and sampling reweighting~\cite{fastrua,phycoder}, maintaining a high proportion of informative rollouts throughout training remains challenging. In particular, the mixed-group yield of Fast-RUA drops below 10\% in the later stages of training, substantially increasing the rollout time required for each policy update. Beyond learning efficiency, RUAs also exhibit limited robustness to distribution shifts, such as changes in object appearance, lighting conditions, sensor noise, and task instructions~\cite{liberopro,liberoplus}.

In this work, we present \textbf{GoodRUA}, a practical post-training recipe derived from a systematic investigation of effective training practices for RUAs. 
% Our goal is to improve both learning efficiency and generalization and to establish a strong baseline for future research. 
Specifically, we investigate three complementary practices. 
First, to reduce uninformative rollouts, we explore
\textbf{dynamic quota sampling} (Section~\ref{sec:sampling}),
which dynamically partitions layouts into different buckets
based on their recent rollout outcomes and allocates sampling
quotas accordingly. This strategy prioritizes layouts that
are more likely to produce informative mixed groups while
maintaining adequate coverage of the training distribution.
We further incorporate cooldown intervals to prevent excessively frequent sampling of individual layouts, and cross-bucket fallback to maintain rollout efficiency when preferred buckets are temporarily unavailable.
%
% Second, to address the cold-start problem on challenging layouts, we investigate \textbf{corrective on-policy distillation}, where a teacher provides corrective supervision at intermediate states encountered during the student's own rollouts. 
Second, to address the exploration cold-start problem on challenging layouts, we investigate \textbf{corrective on-policy distillation} (Section~\ref{sec:teacher}), where a teacher provides corrective supervision at intermediate states encountered during the student's unsuccessful rollouts. 
The resulting corrective demonstrations are incorporated as auxiliary supervision during subsequent online RL, helping bootstrap autonomous exploration without requiring online teacher inference. Once the student begins to succeed on these challenging layouts, dynamic quota sampling further facilitates learning by prioritizing the newly informative layouts.
% Corrective trajectories are collected once from an intermediate RL checkpoint and subsequently used alongside online RL, helping the student discover successful behaviors that would otherwise be difficult to obtain through autonomous exploration alone. 
% Finally, to improve visual robustness, we explore \textbf{group-consistent visual augmentation} (Section~\ref{sec:aug}), applying a shared photometric transformation within each rollout group to maintain comparable visual conditions for relative advantage estimation while ensuring consistency between rollout generation and policy updates. 
%
Finally, to improve visual robustness, we explore \textbf{group-consistent visual augmentation} (Section~\ref{sec:aug}), sharing augmentation parameters for photometric changes, noise, and blur across rollouts within each group to maintain comparable visual conditions for relative advantage estimation. The augmented observations are cached and reused during policy optimization to ensure consistency between rollout generation and policy updates.
Together, these practices form an efficient and effective post-training recipe for RUAs.

We evaluate GoodRUA on all 40 tasks of LIBERO~\cite{libero}, as well as on two generalization benchmarks, LIBERO\hy PRO~\cite{liberopro} and LIBERO\hy Plus~\cite{liberoplus}.
In particular, compared with the state-of-the-art Fast-RUA~\cite{fastrua} under matched initialization and hardware settings, GoodRUA increases the cumulative mixed-group yield from 17.87\% to 51.02\% over 200 RL updates, achieving a 3.37$\times$ speedup in rollout collection and a 2.42$\times$ speedup in overall online training.
Moreover, GoodRUA reaches a validation success rate of 92\% in just 6.28 hours, 5.0$\times$ faster than Fast-RUA. At the end of 200 RL updates, GoodRUA achieves success rates of 98.50\%, 88.12\%, and 86.79\% on LIBERO, LIBERO\hy PRO, and LIBERO\hy Plus, outperforming Fast-RUA by 6.50, 3.75, and 2.86 percentage points, respectively.

Our main contributions are summarized as follows:
\begin{itemize}
    \item We conduct a systematic empirical study of RUA post-training, identifying effective practices for improving rollout efficiency, facilitating exploration on challenging tasks, and enhancing visual robustness.
    Through controlled experiments and ablation studies, we provide insights into the effectiveness of these practices.

    \item We establish GoodRUA as a strong and practical baseline for RUA post-training, achieving substantial improvements in both training efficiency and manipulation performance across standard and generalization benchmarks.
\end{itemize}

\section{Related Work}
\label{sec:related}

\noindent{\sffamily\bfseries Embodied Manipulation Policies and Robot-Use Agents}\quad End-to-end visuomotor policies~\cite{chi2023diffusion,chang2026EfficientFlow,kim2024openvla,wang2026blockvla,brohan2022rt} have made rapid progress in robotic manipulation, including conditional diffusion models for multimodal action trajectories such as Diffusion Policy~\cite{chi2023diffusion} and large-scale vision-language-action models such as OpenVLA~\cite{kim2024openvla}. Nevertheless, pure imitation policies remain bounded by demonstration coverage and degrade under shifts in object appearance, lighting, layout, and goal specification~\cite{libero,liberopro,liberoplus}. A complementary paradigm leverages language models' code-generation and tool-use capabilities. Code as Policies~\cite{liang2023code} compiles natural-language instructions into executable code invoking perception and control primitives. More recently, Robot-Use Agents (RUAs) unify multi-turn perception, reasoning, and execution in closed-loop code interaction: OpenRUA~\cite{openrua} explores zero-shot visuomotor control without predefined high-level primitives, while Fast-RUA~\cite{fastrua} combines dedicated 3D perception tools, concise SFT, and simulated online RL for sub-second real-time control. Unlike prior RUA works focusing on inference latency or tool-interface design, we target sample-yield collapse and long-horizon exploration bottlenecks during online RL post-training.

\noindent{\sffamily\bfseries GRPO and Informative Rollout Scheduling}\quad Group Relative Policy Optimization (GRPO)~\cite{grpo} eliminates explicit value networks by normalizing rewards within same-state rollout groups, becoming a standard post-training method for both language and embodied agents. Under binary terminal rewards, however, all-win and all-fail groups produce zero variance and waste rollouts: DAPO~\cite{yu2025dapo} filters zero-variance groups dynamically in LLM RL; PLR~\cite{jiang2021plr} prioritizes environment levels by learning potential in automatic curriculum learning; in embodied code-agent post-training, Fast-RUA~\cite{fastrua} applies mixed-group filtering and downweights all-win layouts, while Phycoder~\cite{phycoder} performs task-level reweighting and self-replay guided by binomial mixed-group probability. Yet passive filtering cannot prevent saturated layouts from being repeatedly dispatched, and coarse task-level weights cannot track non-stationary layout-level success rates within each task. GoodRUA maintains layout-level four-bucket dynamic quotas with cooldown-constrained cross-bucket fallback via an explicit dispatch cost and recent-window diversity re-ranking, sustaining high valid-group yield and balanced task coverage throughout training.

\noindent{\sffamily\bfseries On-Policy Distillation, Asymmetric Distillation, and Visual Augmentation}\quad Combining expert demonstrations with online interaction is a well-established remedy for sparse-reward exploration stalls: DAgger~\cite{ross2011dagger} and HG-DAgger~\cite{kelly2019hgdagger} query expert corrections on policy-visited states to mitigate covariate shift, while JSRL~\cite{uchendu2023jsrl} and RLPD~\cite{ball2023rlpd} accelerate online RL using guide policies or offline data mixtures. Another line of work trains asymmetric critics or privileged teachers from simulator ground-truth state (e.g., object poses or dynamics) and distills them into vision policies~\cite{pinto2018asymmetric,chen2019lbc}, yet actions synthesized from privileged state may not be reproducible by an autonomous policy observing only visible images. GoodRUA instead performs unprivileged corrective on-policy distillation: on failed or deviated states visited during student rollouts, a teacher sharing identical visible observations and tool interfaces supplies corrective actions, with action masking supervising only post-intervention teacher tokens and staying strictly decoupled from online group rewards. Finally, visual augmentation such as DrQ~\cite{yarats2021drq} improves robustness in pixel-based RL, but independent per-rollout augmentation in asynchronous GRPO injects extraneous visual-difficulty variance into relative advantages and creates rollout--update observation mismatch; our group-consistent visual perturbation augmentation with cached frames eliminates both sources of bias.

\section{Method}
\label{sec:method}

\subsection{Problem Formulation and Overview}
\label{sec:overview}

Consider closed-loop multi-task embodied manipulation. Let $\mathcal{K}$ denote the task set (indexed by $m \in \mathcal{K}$) and $\mathcal{D}_{\mathrm{train}}$ the set of training initial layouts ($N = |\mathcal{D}_{\mathrm{train}}|$), where each layout $s \in \mathcal{D}_{\mathrm{train}}$ belongs to task $m_s$. During interaction, a policy $\pi_\theta$ parameterized by $\theta$ takes multi-view visual observations and tool execution feedback and generates a length-$T$ trajectory $\tau = (o_1, a_1, \dots, o_t, a_t, \dots, o_T, a_T)$, where $t \in \{1, \dots, T\}$ indexes steps within an episode and $(o_t, a_t)$ denote the observation feedback and action call at step $t$. The environment provides only a binary terminal reward $r(\tau) \in \{0, 1\}$ upon episode termination. Throughout this paper, $u \in \mathbb{N}_+$ denotes the global policy update step (distinct from episode step $t$), and $\theta_{\mathrm{old}}$ denotes the behavior-policy parameters used during asynchronous rollout collection.

In GRPO, for a given layout $s$, we sample $G$ independent rollouts $\{\tau_j\}_{j=1}^{G}$ using $\pi_{\theta_{\mathrm{old}}}$ with terminal rewards $\{r_j\}_{j=1}^{G}$. Without a value network or KL penalty, GRPO computes trajectory-level relative advantages via within-group standardization:
\begin{equation}
\hat{A}_j = \frac{r_j - \bar{r}}{\hat{\sigma}_r + \varepsilon},
\label{eq:grpo}
\end{equation}
where $\varepsilon > 0$ is a numerical stability constant, and $\bar{r}$ and $\hat{\sigma}_r$ denote the group reward mean and sample standard deviation, respectively.
Asynchronous zero-variance filtering discards all-win ($c = G$) and all-fail ($c = 0$) groups (where $c = \sum_{j=1}^{G} r_j$). Each policy update aggregates $B$ valid mixed groups ($1 \le c \le G-1$) into a token-averaged clipped importance-sampling objective:
\begin{equation}
\mathcal{L}_{\mathrm{GRPO}}(\theta) = -\frac{1}{Z} \sum_{b=1}^{B}\sum_{j=1}^{G}\sum_{i \in O_{b,j}}
\min\!\Bigl(\rho_{b,j,i}\hat{A}_{b,j},\;
\operatorname{clip}\bigl(\rho_{b,j,i}, 1\!-\!\epsilon_{\mathrm{clip}}, 1\!+\!\epsilon_{\mathrm{clip}}\bigr)\hat{A}_{b,j}\Bigr),
\label{eq:grpo_loss}
\end{equation}
where $O_{b,j}$ is the index set of policy action tokens in trajectory $j$ of group $b$ (excluding environment observations and tool feedback), $Z = \sum_{b=1}^{B}\sum_{j=1}^{G} |O_{b,j}|$ is the total action-token count, $y_i$ and $h_i$ are the $i$-th output token and its multimodal context history, $\rho_{b,j,i} = \pi_\theta(y_i \mid h_i) / \pi_{\theta_{\mathrm{old}}}(y_i \mid h_i)$ is the token-level importance ratio, and $\epsilon_{\mathrm{clip}} > 0$ is the clipping threshold.

Let $p(s) \in [0, 1]$ denote the true single-episode success probability of layout $s$. Under conditional independence, the theoretical probability of sampling a valid mixed group is~\cite{fastrua,phycoder}
\begin{equation}
P_{\mathrm{mix}}(s) = 1 - p(s)^G - \bigl(1 - p(s)\bigr)^G.
\label{eq:pmix}
\end{equation}
Eq.~\eqref{eq:pmix} is symmetric around $p(s)=0.5$, peaking at $1 - 2^{1-G}$ (99.22\% for $G=8$, and 65.64\% at both $p=1/8$ and $p=7/8$), while collapsing rapidly at both tails: at the high-saturation tail ($p(s)\to 1$), filtered all-win groups inflate rollout wait times; at the zero-success tail ($p(s)\to 0$), repeated all-fail groups yield $\hat{A}_j \equiv 0$ and stall exploration.

\begin{figure}[t]
  \centering
  \includegraphics[width=\textwidth]{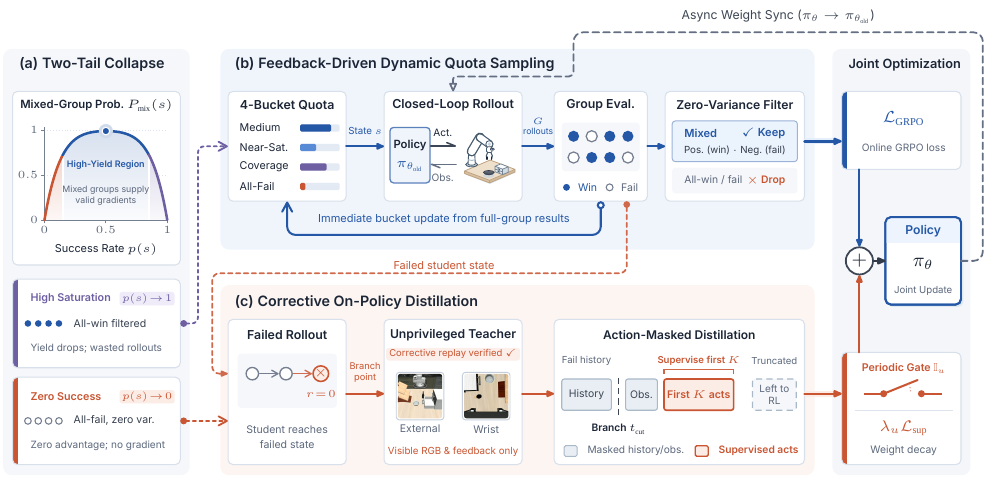}
  \caption{Overview of the unified GoodRUA online post-training framework. (a) Mixed-group probability under binary terminal rewards (Eq.~\eqref{eq:pmix}), illustrating sharp yield collapse at both the high-saturation ($p \to 1$) and zero-success ($p \to 0$) tails. (b) Feedback-driven four-bucket dynamic quota sampling and closed-loop rollout: the two high-yield buckets perform cross-bucket fallback under per-layout cooldown via Eq.~\eqref{eq:dispatch_cost} with recent-window diversity re-ranking, full-group outcomes update bucket membership prior to zero-variance filtering, and valid mixed groups compute $\mathcal{L}_{\mathrm{GRPO}}$. (c) Corrective on-policy distillation: failed rollouts from (b) supply failed student states; an unprivileged teacher intervenes at step $t_{\mathrm{cut}}$, generates replay-verified corrective actions using only external/wrist visible RGB images and tool feedback, masks student history and observation tokens to supervise only post-intervention teacher actions (up to $K_m$ steps), and applies trigger gate $\mathbb{I}_u$ and decaying weight $\lambda_u$ to form $\lambda_u\mathcal{L}_{\mathrm{sup}}$. The right joint-optimization block updates $\pi_\theta$ from both losses and asynchronously syncs weights to $\pi_{\theta_{\mathrm{old}}}$. Online rollouts and evaluation use no teacher hints; group-consistent visual perturbation augmentation (Section~\ref{sec:aug}) runs during online rollouts and is disabled at evaluation.}
  \label{fig:framework}
\end{figure}

\noindent{\sffamily\bfseries GoodRUA Overview}\quad Targeting both tails of Eq.~\eqref{eq:pmix}, GoodRUA integrates three complementary modules (Figure~\ref{fig:framework}): (1) dynamic quota sampling (Section~\ref{sec:sampling}), which dynamically buckets layouts by their latest student win count and focuses on high-yield layouts via cooldown-constrained cross-bucket fallback and recent-window diversity re-ranking; (2) corrective on-policy distillation (Section~\ref{sec:teacher}), where an unprivileged teacher supplies visible-observation corrective actions on stalled student states under action-masked supervision decoupled from online group rewards; and (3) group-consistent visual perturbation augmentation (Section~\ref{sec:aug}), which improves visual and sensor-noise robustness without perturbing within-group advantages or rollout--update alignment.

\subsection{Dynamic Quota Sampling}
\label{sec:sampling}

Because the true success probability $p(s)$ is unobservable and non-stationary during training, GoodRUA tracks each training layout's most recent autonomous student win count $k(s) \in \{0, 1, \dots, G\} \cup \{\emptyset\}$ ($\emptyset$ denotes unsampled). For $G \ge 3$, this dynamically partitions all $N$ layouts into four mutually exclusive state buckets (Table~\ref{tab:buckets}); let $b_u(s) \in \{1, 2, 3, 4\}$ denote the bucket of layout $s$ at update step $u$.

\begin{table}[t]
  \centering
  \caption{Four mutually exclusive layout state buckets defined by latest autonomous student win count $k(s)$ ($G \ge 3$).}
  \label{tab:buckets}
  \small
  \begin{tabular*}{\textwidth}{@{\extracolsep{\fill}}lll@{}}
    \toprule
    \rowcolor{metabg}
    {\sffamily\bfseries State Bucket} & {\sffamily\bfseries Membership Criterion} & {\sffamily\bfseries Functional Role} \\
    \midrule
    $\mathcal{B}_1$ (Medium) & $1 \le k(s) \le G-2$ & Focus on high-yield layouts for informative gradients \\
    $\mathcal{B}_2$ (Near-Saturation) & $k(s) = G-1$ & Consolidate near-saturated layouts; cross-bucket partner of $\mathcal{B}_1$ \\
    $\mathcal{B}_3$ (Coverage) & $k(s) \in \{G, \emptyset\}$ & Maintain periodic full coverage and prevent forgetting \\
    $\mathcal{B}_4$ (All-Fail) & $k(s) = 0$ & Reserve probing budget to capture first breakthroughs \\
    \bottomrule
  \end{tabular*}
\end{table}

The scheduler operates in batches constructed as random permutations of length $L = \sum_{i=1}^{4} q_i$ according to integer bucket quotas $\mathbf{q} = (q_1, q_2, q_3, q_4)$, maintaining a batch request queue $\mathcal{Q}$ from which each dispatch pops a requested bucket $d \in \{1, 2, 3, 4\}$. Candidate filtering excludes layouts currently in flight (active set $\mathcal{R}$) and tasks that have reached their per-batch cap $M_{\max}$ (with $n_{\mathrm{task}}(m)$ counting groups dispatched to task $m$ in the current batch), defining the eligible layout set $\mathcal{E}_u = \{s \in \mathcal{D}_{\mathrm{train}}\setminus\mathcal{R} \mid n_{\mathrm{task}}(m_s) < M_{\max}\}$. To prevent short-horizon oversampling and local overfitting on a few productive layouts, each layout obeys a $C$-step cooldown requiring at least $C$ intervening update steps between consecutive dispatches. Letting $u_{\mathrm{cool}}(s)$ denote the update step when layout $s$ was last dispatched ($u_{\mathrm{cool}}(s) = -\infty$ if never dispatched), its \textbf{remaining cooldown} at step $u$ is $\Delta_u(s) = \max\bigl(0,\, C + 1 - (u - u_{\mathrm{cool}}(s))\bigr)$ ($\Delta_u(s) = 0$ upon first dispatch or full cooldown). We refer to the two productive buckets---medium ($\mathcal{B}_1$) and near-saturation ($\mathcal{B}_2$)---collectively as the \textbf{high-yield buckets}. When a requested high-yield bucket is temporarily depleted by cooldown or concurrent occupancy, the scheduler allows cross-bucket fallback between $\{1, 2\}$ and up to $R_{\max} \in [0, C]$ steps of cooldown relaxation, avoiding premature fallback to low-yield coverage layouts.

When $d \in \{1, 2\}$, we form the high-yield candidate set $\mathcal{A}_u = \{s \in \mathcal{E}_u \cap (\mathcal{B}_1 \cup \mathcal{B}_2) \mid \Delta_u(s) \le R_{\max}\}$. If $\mathcal{A}_u \neq \emptyset$, we select from the minimum dispatch-cost set:
\begin{equation}
J_u(s \mid d) = 2\,\Delta_u(s) + \mathbb{I}\bigl[b_u(s) \ne d\bigr], \qquad s^* \in \arg\min_{s \in \mathcal{A}_u} J_u(s \mid d).
\label{eq:dispatch_cost}
\end{equation}
Eq.~\eqref{eq:dispatch_cost} combines only remaining cooldown $\Delta_u(s)$ (penalty 2 per step relaxed) and the cross-bucket indicator $\mathbb{I}[b_u(s) \ne d]$ (penalty 1), encoding ``\textbf{preserve full cooldown ($\Delta_u(s)=0$) first; at equal cooldown, prefer the requested bucket before falling back to the companion high-yield bucket}'' (e.g., for $C=5, R_{\max}=2$, remaining cooldowns 0, 1, and 2 correspond to in-bucket/cross-bucket costs $(0,1)$, $(2,3)$, and $(4,5)$). To prevent gradients from concentrating on a few easily mixed tasks, GoodRUA applies \textbf{recent-window diversity re-ranking} inside $\mathcal{C}^*$: letting $h_H(m_s)$ and $h_H(s)$ count valid mixed groups produced by task $m_s$ and layout $s$ over the past $H$ updates, we narrow $\mathcal{C}^*$ to candidates minimizing $(h_H(m_s), h_H(s))$. If $\mathcal{A}_u = \emptyset$, coverage fallback first prioritizes unsampled layouts of recently active tasks before scanning $\mathcal{B}_3 \to \mathcal{B}_4$ under full cooldown ($\Delta_u(s) = 0$) within $\mathcal{E}_u$; requests $d \in \{3, 4\}$ enforce full cooldown along $\mathcal{B}_3 \to \mathcal{B}_1 \to \mathcal{B}_2 \to \mathcal{B}_4$ and $\mathcal{B}_4 \to \mathcal{B}_3 \to \mathcal{B}_1 \to \mathcal{B}_2$. Remaining ties prioritize the least-recently sampled suite, task, layout, and fewest completions (uniformly at random on remaining ties). Upon completion of each student group---before zero-variance filtering---layout $s$ leaves $\mathcal{R}$ and updates $k(s)$ and $h_H$ immediately (Algorithm~\ref{alg:quota}); validation and teacher rollouts never enter scheduler statistics.

\begin{figure}[t]
  \centering
  \phantomsection
  \refstepcounter{algcounter}
  \label{alg:quota}
  \small
  \begin{tabular}{@{}p{\linewidth}@{}}
    \toprule
    \rowcolor{metabg}
    {\sffamily\bfseries Algorithm~\thealgcounter}\quad Dynamic Quota Sampling \\
    \midrule
    {\sffamily\bfseries Input:} $\mathcal{D}_{\mathrm{train}}$, quotas $\mathbf{q}=(q_1,q_2,q_3,q_4)$, cooldown $C$, relaxation $R_{\max}$, task cap $M_{\max}$, window $H$ \\
    {\sffamily\bfseries Init:} Active set $\mathcal{R}\leftarrow\emptyset$, batch queue $\mathcal{Q}\leftarrow\emptyset$, $k(s)\leftarrow\emptyset$, $u_{\mathrm{cool}}(s)\leftarrow -\infty$ \\
    \midrule
    {\sffamily\bfseries Procedure} $\textsc{Dispatch}(u)$: \\
    \hspace{0.8em}1:\;{\sffamily\bfseries if} $\mathcal{Q}=\emptyset$ {\sffamily\bfseries then} populate $\mathcal{Q}$ with a random permutation matching $\mathbf{q}$; reset batch task counts $n_{\mathrm{task}}(\cdot)\leftarrow 0$ \\
    \hspace{0.8em}2:\;Pop requested bucket $d\leftarrow\textsc{Pop}(\mathcal{Q})$; exclude $\mathcal{R}$ and capped tasks to form $\mathcal{E}_u$; compute remaining cooldown $\Delta_u(s)$ \\
    \hspace{0.8em}3:\;{\sffamily\bfseries if} $d\in\{1,2\}$ and $\mathcal{A}_u\neq\emptyset$ {\sffamily\bfseries then} set $\mathcal{C}^*=\arg\min_{s\in\mathcal{A}_u} J_u(s\mid d)$ via Eq.~\eqref{eq:dispatch_cost}, keeping min recent mixed counts $(h_H(m_s), h_H(s))$ \\
    \hspace{0.8em}4:\;{\sffamily\bfseries else} take first non-empty full-cooldown ($\Delta_u(s)=0$) subset $\mathcal{C}^*\subseteq\mathcal{E}_u$ along fallback order ($d\in\{1,2\}$: active-task unsampled then $\mathcal{B}_3\!\to\!\mathcal{B}_4$; $d=3$: $\mathcal{B}_3\!\to\!\mathcal{B}_1\!\to\!\mathcal{B}_2\!\to\!\mathcal{B}_4$; $d=4$: $\mathcal{B}_4\!\to\!\mathcal{B}_3\!\to\!\mathcal{B}_1\!\to\!\mathcal{B}_2$) \\
    \hspace{0.8em}5:\;Pick $s^*\in\mathcal{C}^*$ by least-recently sampled suite, task, layout, and fewest completions (random tie-break) \\
    \hspace{0.8em}6:\;$\mathcal{R}\leftarrow\mathcal{R}\cup\{s^*\}$, $u_{\mathrm{cool}}(s^*)\leftarrow u$, $n_{\mathrm{task}}(m_{s^*})\mathrel{+}=1$; {\sffamily\bfseries return} $s^*$ \\
    {\sffamily\bfseries Procedure} $\textsc{OnGroupEvaluated}(s, c)$: \\
    \hspace{0.8em}7:\;$\mathcal{R}\leftarrow\mathcal{R}\setminus\{s\}$, $k(s)\leftarrow c$ \quad(refreshes bucket and recent-window counts $h_H$ before filtering) \\
    \bottomrule
  \end{tabular}
\end{figure}

\subsection{Corrective On-Policy Distillation and Joint Optimization}
\label{sec:teacher}

For difficult tasks where $p(s)\to 0$, GoodRUA introduces corrective on-policy distillation decoupled from online group rewards: the student rolls out autonomously in simulation until reaching a failure or deviation state, a stronger teacher reads the current visible observations and tool feedback to predict corrective actions, and the student learns those actions before updating its policy and resuming closed-loop rollouts. Three principles govern this loop. (1) {\sffamily\bfseries Mid-trajectory takeover and initial-state entry ($t_{\mathrm{cut}}\ge 0$)}: The teacher takes over from a failed or deviated student state ($t_{\mathrm{cut}}>0$, aligning with policy-visited bottlenecks while masking prior failed steps) or intervenes from the initial state ($t_{\mathrm{cut}}=0$) on early-stalling tasks; only replay-verified corrective trajectories are retained. (2) {\sffamily\bfseries Observation and interface equivalence}: The teacher uses exclusively the same multi-view visible RGB images and standard tool feedback as the student, without privileged simulator state or validation layouts. (3) {\sffamily\bfseries Action-masked supervision with optional step truncation}: The mask $M_u$ includes only post-$t_{\mathrm{cut}}$ teacher action tokens (masking student history, observations, and tool feedback), supports an optional per-task step cap $K_m$, and never enters the $G$ student rollouts in Eq.~\eqref{eq:grpo}.

Let $\mathcal{U}_{\mathrm{sup}} \subset \mathbb{N}_+$ denote the set of distillation-triggered update steps, with binary gate $\mathbb{I}_u = \mathbb{I}[u \in \mathcal{U}_{\mathrm{sup}}] \in \{0, 1\}$. Non-triggered steps run standard GRPO updates, whereas triggered steps jointly optimize both losses in the same parameter update and gradient-clipping pass:
\begin{equation}
\mathcal{L}_u(\theta) = \mathcal{L}_{\mathrm{GRPO}}(\theta) + \mathbb{I}_u \cdot \lambda_u \mathcal{L}_{\mathrm{sup},u}(\theta), \qquad
\mathcal{L}_{\mathrm{sup},u}(\theta) = -\frac{1}{|M_u|} \sum_{i \in M_u} \log \pi_\theta(y_i \mid h_i),
\label{eq:joint}
\end{equation}
where $y_i$ and $h_i$ denote the $i$-th output token and its context history, and $\lambda_u$ decays piecewise. This action-masked cross-entropy supervises teacher action tokens directly without white-box teacher logits, supporting black-box or heterogeneous teachers; rollouts and evaluation use no teacher hints.

\subsection{Group-Consistent Visual Perturbation Augmentation}
\label{sec:aug}

In multimodal online GRPO, applying independent visual perturbations to rollouts within the same group introduces extraneous visual-difficulty differences into relative advantages $r_j - \bar{r}$, while re-sampling augmentations between rollout and gradient updates creates observation mismatch between $\pi_{\theta_{\mathrm{old}}}(\cdot \mid \tilde{o})$ and $\pi_\theta(\cdot \mid \tilde{o}')$. GoodRUA therefore applies group-consistent visual perturbation augmentation. Let $\mathcal{T}_\alpha(\cdot)$ combine brightness and contrast photometric shifts ($\alpha_b \sim \mathcal{U}[1-\delta_b, 1+\delta_b]$, $\alpha_c \sim \mathcal{U}[1-\delta_c, 1+\delta_c]$, triggered with probability $p_{\mathrm{aug}}$, where $\mathcal{U}[\cdot]$ is the uniform distribution and $\delta_b, \delta_c > 0$ control amplitude) with independent weak Gaussian sensor noise (probability $p_{\mathrm{noise}}$) and weak Gaussian blur (probability $p_{\mathrm{blur}}$). Using a fixed per-group random seed, all $G$ rollouts in a group share one parameter realization $\alpha$ across every step $t$ and camera view, yielding $\tilde{o}_{j,t}=\mathcal{T}_\alpha(o_{j,t})$. Augmented frames are cached and reused directly in Eq.~\eqref{eq:grpo_loss}, and augmentation is disabled at evaluation.

\section{Experiments and Analysis}
\label{sec:exp}

\subsection{Experimental Setup}
\label{sec:setup}

All runs initialize from the same Fast-RUA-27B-SFT policy~\cite{fastrua} (Qwen3.8-27B backbone) and train for 200 steps across all 40 multi-task benchmarks in the four LIBERO suites~\cite{libero} (Spatial, Object, Goal, and LIBERO-10; 10 tasks per suite). For each task, 50 initial layouts are strictly partitioned into disjoint training (40 layouts, $N=1{,}600$) and held-out validation (10 layouts, 400 episodes total) sets. Cross-perturbation generalization is evaluated on two fixed benchmarks: LIBERO\hy PRO~\cite{liberopro} (160 episodes, 4 perturbation categories per task) and LIBERO\hy Plus~\cite{liberoplus} (280 episodes, 7 perturbation categories per task). All evaluations run without teacher hints or data augmentation on identical initial layouts and perturbation variants, using greedy decoding on LIBERO validation and sampling decoding (temperature 1.0, $\mathrm{top\_p}=0.95$) on PRO and Plus.

Our primary comparison contrasts two methods over 200 steps from the same SFT checkpoint on the same hardware cluster (constant $\mathrm{lr}=10^{-6}$, $G=8$, $B=8$): {\sffamily\bfseries Fast-RUA}~\cite{fastrua} serves as the online GRPO baseline; {\sffamily\bfseries GoodRUA} launches dynamic quota sampling with recent-window diversity re-ranking from empty history ($\mathbf{q}=(8,4,7,1)$, $L=20$, $C=5$, $R_{\max}=2$, $M_{\max}=3$, $H=20$), enables group-consistent visual perturbation augmentation ($p_{\mathrm{aug}}=0.25$, $\delta_b=\delta_c=0.1$, $p_{\mathrm{noise}}=p_{\mathrm{blur}}=0.10$), and introduces unprivileged corrective distillation teaching across 6 hard long-horizon tasks ($\lambda_u \in \{0.05, 0.025, 0.02\}$, covering bottom drawer, top drawer, microwave, and related multi-stage tasks, with failed-state corrective teaching and short-horizon supervision). Section~\ref{sec:ablation} further isolates each component via same-start 200-step controlled ablations.

\begin{table}[t]
  \centering
  \caption{Unprompted success rates of Fast-RUA and GoodRUA from the same SFT checkpoint at matched step 200 on LIBERO and cross-perturbation benchmarks (best per column in bold).}
  \label{tab:main}
  \footnotesize
  \begin{tabular*}{\textwidth}{@{\extracolsep{\fill}}lccc@{}}
    \toprule
    \rowcolor{metabg}
    {\sffamily\bfseries Method (Matched SFT Init, Step 200, $\mathrm{lr}=10^{-6}$)} & {\sffamily\bfseries LIBERO} & {\sffamily\bfseries LIBERO\hy PRO} & {\sffamily\bfseries LIBERO\hy Plus} \\
    \midrule
    Fast-RUA & 92.00\% & 84.38\% & 83.93\% \\
    {\sffamily\bfseries GoodRUA} & \textbf{98.50\%} & \textbf{88.12\%} & \textbf{86.79\%} \\
    \midrule
    Relative Gain ($\Delta$) & +6.50\,pp & +3.75\,pp & +2.86\,pp \\
    \bottomrule
  \end{tabular*}
\end{table}

\begin{table}[t]
  \centering
  \caption{Sampling efficiency and training runtime over steps 1--200 on the same hardware cluster (training time sums rollout wait and policy update; Fast-RUA stopped without logging step 190 and is aggregated over its 199 logged steps, with per-step group reduction and cumulative hours saved computed over matched 199 steps).}
  \label{tab:eff}
  \footnotesize
  \setlength{\tabcolsep}{3.5pt}
  \begin{tabular*}{\textwidth}{@{\extracolsep{\fill}}lcccccc@{}}
    \toprule
    \rowcolor{metabg}
    {\sffamily\bfseries Method (Steps 1--200)} & {\sffamily\bfseries Sampled Groups} & {\sffamily\bfseries Cum. Yield} & {\sffamily\bfseries Median} & {\sffamily\bfseries Rollout Wait (s)} & {\sffamily\bfseries Step Time (s)} & {\sffamily\bfseries Total Train (h)} \\
    \midrule
    Fast-RUA & 8,907 & 17.87\% & 22.86\% & 463.37 & 567.24 & 31.36 \\
    {\sffamily\bfseries GoodRUA} & \textbf{3,136} & \textbf{51.02\%} & \textbf{58.82\%} & \textbf{137.68} & \textbf{233.98} & \textbf{13.00} \\
    \midrule
    Change & $-65.0\%$ & +33.15\,pp & +35.96\,pp & $-70.3\%$ (3.37$\times$) & $-58.8\%$ (2.42$\times$) & $-18.42$ \\
    \bottomrule
  \end{tabular*}
\end{table}

\subsection{Main Results and Cross-Perturbation Generalization}
\label{sec:main_results}

\begin{figure}[t]
  \centering
  \includegraphics[width=\textwidth]{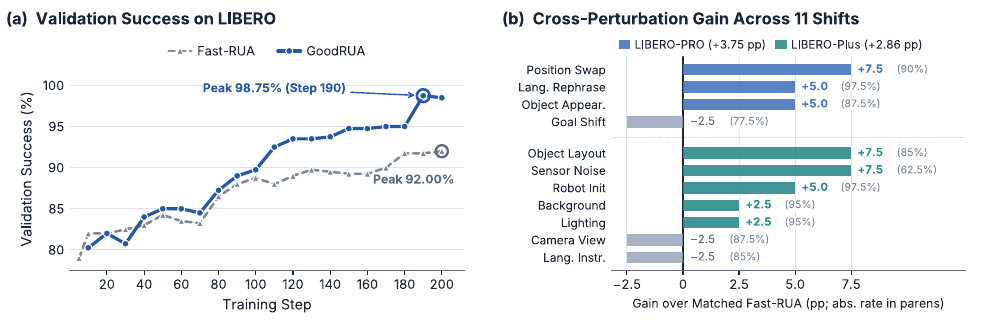}
  \caption{Validation success curves on LIBERO and matched step-200 cross-perturbation gains across 11 shift dimensions. (a) Validation success rate of Fast-RUA vs.\ GoodRUA evaluated every 10 steps on LIBERO, peaking at 92.00\% and 98.75\%. (b) Success-rate gains (pp; GoodRUA absolute rates in parentheses) of GoodRUA over matched step-200 Fast-RUA across all 4 LIBERO\hy PRO and 7 LIBERO\hy Plus perturbation dimensions, improving on 8 dimensions and dipping slightly on 3.}
  \label{fig:val}
\end{figure}

Table~\ref{tab:main} and Figure~\ref{fig:val}a compare overall performance over steps 1--200 from the identical SFT checkpoint. Fast-RUA reaches 88.75\% at step 100 and climbs slowly, hitting 90.00\% at step 170 (25.23\,h) and 92.00\% at step 200 (31.36\,h; 84.38\% on LIBERO\hy PRO, 83.93\% on LIBERO\hy Plus). In contrast, GoodRUA surpasses 92\% at step 110 (92.50\% in 6.28\,h, 5.0$\times$ faster to reach 92\%) and stabilizes at 98.75\%--98.50\% over steps 190--200. At matched step 200, GoodRUA reaches 98.50\%, 88.12\%, and 86.79\% on LIBERO, PRO, and Plus (+6.50, +3.75, and +2.86\,pp over Fast-RUA), scoring 56/60 across the 6 hard tasks while holding 338/340 on the remaining 34 tasks without regression.

Across all 11 standard shift dimensions at step 200 (Figure~\ref{fig:val}b), GoodRUA improves on 8 dimensions and dips slightly ($-2.5$\,pp) on 3: the largest gains appear on spatial geometry and imaging noise robustness (position swap, object layout, and sensor noise +7.5\,pp each; language rephrasing, object appearance, and robot init +5.0\,pp each; background and lighting +2.5\,pp each; only goal shift, camera view, and language instruction dip by $-2.5$\,pp). Gains on sensor noise, lighting, and background reflect the robustness conferred by Section~\ref{sec:aug} augmentation.

\begin{figure}[t]
  \centering
  \includegraphics[width=\textwidth]{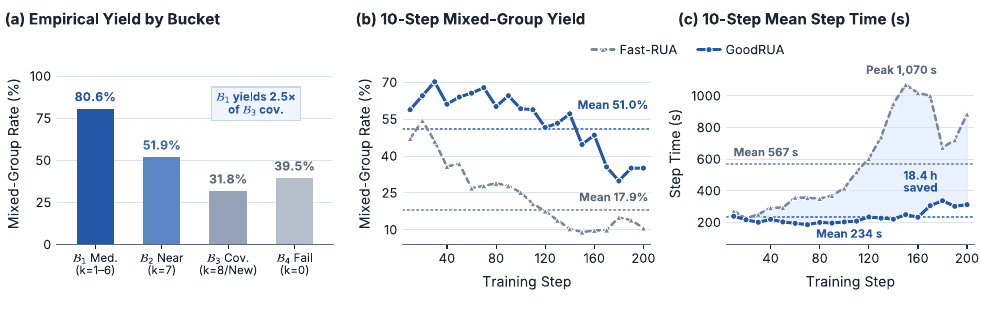}
  \caption{Sampling efficiency and per-step training duration over steps 1--200. (a) Empirical valid-group yield across the four state buckets over all 3,136 sampled groups in GoodRUA (medium bucket $\mathcal{B}_1$ reaches 80.6\%, $\sim$2.5$\times$ the yield of coverage $\mathcal{B}_3$). (b) 10-step mixed-group yield trajectories and cumulative means (17.9\% vs.\ 51.0\%) for Fast-RUA and GoodRUA. (c) 10-step mean step time and full-run averages (567\,s vs.\ 234\,s; shaded area marks 18.42\,h saved across matched 199 steps, peaking at a 4.30$\times$ speedup in steps 141--150).}
  \label{fig:sampling}
\end{figure}

\subsection{Sampling Efficiency and Per-Step Speedup}
\label{sec:efficiency}

Steady mixed-group yield under dynamic quota sampling translates directly into substantial training acceleration (Table~\ref{tab:eff}, Figure~\ref{fig:sampling}b--c). Over matched steps 1--120, Fast-RUA samples 3,242 groups (29.61\% yield, 358.65\,s/step), whereas GoodRUA samples only 1,553 ($-52.1\%$), lifting yield to 61.82\% and reducing step time to 208.02\,s ($-42.0\%$). Across the full 1--200 horizon, Fast-RUA's late-stage 10-step yield collapses to 9.05\%--10.71\% (cumulative 17.87\%, median 22.86\%) over 8,907 sampled groups, while GoodRUA samples only 3,136 groups ($-65.0\%$ per step) and maintains a 51.02\% cumulative yield (median 58.82\%). Consequently, per-step rollout wait drops from 463.37\,s to 137.68\,s ($-70.3\%$, 3.37$\times$ rollout speedup); peak per-step training time over steps 141--150 falls from 1,070.1\,s to 248.7\,s (4.30$\times$ peak speedup); and full-run mean step time declines from 567.24\,s to 233.98\,s ($-58.8\%$, 2.42$\times$ speedup, saving 18.42\,h across matched 199 steps). Meanwhile, unprivileged corrective distillation backpropagation averages 2.62\,s per triggered step, or 2.20\,s amortized per step ($<1.0\%$ of step time).

Stratifying all 3,136 sampled groups in GoodRUA by state bucket (Figure~\ref{fig:sampling}a), medium bucket $\mathcal{B}_1$ ($k \in \{1\text{--}6\}$) achieves an empirical valid-group yield of 80.62\%, far exceeding near-saturation $\mathcal{B}_2$ ($k=7$, 51.90\%), all-fail $\mathcal{B}_4$ ($k=0$, 39.47\%), and coverage $\mathcal{B}_3$ ($k \in \{8, \emptyset\}$, 31.75\%), directly explaining why concentrating quotas on the high-yield buckets drives throughput. Examining individual win counts further reveals a sharp asymmetry between $k=1$ (69.32\%) and $k=7$ (51.90\%) despite identical symmetric Eq.~\eqref{eq:pmix} predictions (65.64\%), confirming $k/G \neq p(s)$ and motivating separate complementary tiers.

\subsection{Internal Ablation and Synergy Conditions}
\label{sec:ablation}

To dissect GoodRUA's internal components, Table~\ref{tab:ablation} compares four same-SFT-start 200-step controlled variants. (1) {\sffamily\bfseries w/o Diversity Re-Ranking} lowers 1--200 yield from 51.02\% to 47.58\%, adds 13.9\,s/step, increases the mixed-group share of the top-3 tasks from 28.80\% to 32.38\% (shrinking active layouts from 480 to 454), and drops LIBERO, PRO, and Plus by 2.25, 5.62, and 2.15\,pp, demonstrating the value of diversity re-ranking for balanced multi-task generalization. (2) {\sffamily\bfseries w/o Noise/Blur Aug \& Diversity} further removes weak sensor noise and blur perturbations, lowering validation to 95.25\% (83.75\% PRO). (3) {\sffamily\bfseries w/o Corrective Takeover \& Early Cov.} reverts to an earlier schedule without failed-state takeovers or early coverage, dropping LIBERO and Plus to 95.25\% and 82.14\% while leaving the hardest bottom-drawer task at 1/10. Furthermore, in matched 1--120 sampling ablations, disabling cross-bucket fallback ($R_{\max}=0$) reduces yield to 37.54\% (286.81\,s/step), and static priority sampling drops further to 31.29\% (311.08\,s/step), directly validating Eq.~\eqref{eq:dispatch_cost}.

\begin{table}[t]
  \centering
  \caption{Controlled 200-step internal ablations of GoodRUA from the identical SFT checkpoint (sampling efficiency over steps 1--200; final three columns report step-200 unprompted success rates; \textsuperscript{\dag}cross-perturbation evaluation taken at step 190).}
  \label{tab:ablation}
  \footnotesize
  \setlength{\tabcolsep}{4.0pt}
  \begin{tabular*}{\textwidth}{@{\extracolsep{\fill}}lccccc@{}}
    \toprule
    \rowcolor{metabg}
    {\sffamily\bfseries GoodRUA Variant (200 Steps)} & {\sffamily\bfseries Steps 1--200 Yield} & {\sffamily\bfseries Step Time (s)} & {\sffamily\bfseries LIBERO} & {\sffamily\bfseries LIBERO\hy PRO} & {\sffamily\bfseries LIBERO\hy Plus} \\
    \midrule
    {\sffamily\bfseries GoodRUA (Full)} & \textbf{51.02\%} & 233.98 & \textbf{98.50\%} & \textbf{88.12\%} & \textbf{86.79\%} \\
    \quad w/o Diversity Re-Ranking & 47.58\% & 247.92 & 96.25\% & 82.50\% & 84.64\% \\
    \quad w/o Noise/Blur Aug \& Diversity & 50.58\% & \textbf{230.67} & 95.25\% & 83.75\%\textsuperscript{\dag} & 86.07\%\textsuperscript{\dag} \\
    \quad w/o Corrective Takeover \& Early Cov. & 50.05\% & 244.31 & 95.25\% & 85.00\% & 82.14\% \\
    \bottomrule
  \end{tabular*}
\end{table}

Trajectories across the 6 hard tasks clearly illustrate the synergy threshold between corrective guidance and online amplification. Without failed-state corrective takeovers, the hardest bottom-drawer task records zero autonomous online successes through step 200 (0/512 sampled episodes; validation 1/10). Once GoodRUA introduces failed-state corrective demonstrations and short-horizon supervision, all 6 hard tasks cross the autonomous-success threshold and amplify rapidly under dynamic quota sampling: bowl-to-plate (step 24, 126 mixed groups, 10/10 val.), ketchup (step 5, 55 groups, 10/10), dual-moka (step 8, 117 groups, 10/10), microwave (step 117, 96 groups, 9/10), top drawer (step 143, 45 groups, 8/10), and bottom drawer (step 149, 8 mixed groups, jumping to 9/10 val.).

\section{Conclusion}
\label{sec:conclusion}

We presented \textbf{GoodRUA}, a practical and efficient online GRPO post-training recipe addressing high-saturation yield collapse and exploration cold-start stalls in embodied manipulation under binary terminal rewards. On the sampling side, dynamic quota sampling maintains four mutually exclusive state buckets from latest autonomous student win counts, performs cooldown-constrained cross-bucket fallback via an explicit dispatch cost, and applies recent-window diversity re-ranking to balance multi-task gradients without estimating unobservable true success rates. On the exploration side, unprivileged corrective on-policy distillation shares the exact multi-view visible observations and tool interface with the student, supplies corrective actions on failed student states, masks student failure history and observation tokens, and remains strictly decoupled from online group rewards. In addition, group-consistent visual perturbation augmentation combines photometric shifts with weak sensor noise and blur to improve robustness while preserving within-group relative advantage estimation and rollout--update alignment. Across all 40 LIBERO tasks over steps 1--200, compared with matched-start Fast-RUA, GoodRUA raises cumulative mixed-group yield from 17.87\% to 51.02\%, cuts rollout wait by 70.3\% (3.37$\times$ rollout speedup), and lowers mean step time from 567.24\,s to 233.98\,s (2.42$\times$ speedup, saving 18.42\,h, with corrective distillation updates under 1.0\% of step time). In matched step-200 unprompted evaluation, GoodRUA reaches 98.50\%, 88.12\%, and 86.79\% on LIBERO, LIBERO\hy PRO, and LIBERO\hy Plus (+6.50, +3.75, and +2.86\,pp), surpassing 92\% validation already at step 110 (5.0$\times$ faster).

\renewcommand{\bibfont}{\footnotesize}
\setlength{\bibsep}{0.8pt}
\bibliographystyle{unsrtnat}
\bibliography{main}

\end{document}